\documentclass[cameraready]{Interspeech}
\usepackage{algorithm}
\usepackage{algorithmic} 

\usepackage[utf8]{inputenc}
\usepackage{tikz}
\usepackage{pgfplots}
\usepackage{amsmath, amssymb}
\usepackage{xcolor}
\usepackage{graphicx}
\usepackage{caption}

\title{Pushing the Limits of Compression: Sub-1-Bit Conformer via Variable-Rank Binary Decomposition}

\author[affiliation={1}, orcid=0009-0007-3549-7810, equalcontribution]{Jinsu}{Yeo}
\author[affiliation={1}, orcid=0009-0009-9287-9123, equalcontribution]{Banseok}{Lee}
\author[affiliation={1}, orcid=0000-0002-5452-1990, correspondingauthor]{Youngmin}{Kim}
\address{
    $^1$ Samsung Research, Samsung Electronics, Republic of Korea
}

\email{js.yeo@samsung.com, bs93.lee@samsung.com, ym1012.kim@samsung.com}


\usepackage{comment}
\usepackage{amsfonts}
\usepackage{multirow}
\pgfplotsset{compat=1.18}
\usetikzlibrary{shapes.geometric, arrows.meta, positioning, calc, backgrounds, fit, patterns, shadows, shadows.blur, decorations.pathreplacing}
\tikzset{label_txt/.style={}}

\definecolor{encblue}{RGB}{70, 130, 180}   % SteelBlue for Encoder (Safe)
\definecolor{decured}{RGB}{220, 20, 60}     % Crimson for Decoder (Sensitive)
\definecolor{mygrey}{RGB}{240, 240, 240}    % Background grey
\definecolor{bitgold}{RGB}{218, 165, 32}    % Gold for scales
\definecolor{failred}{RGB}{200, 60, 60}     % Red for RTN failure

\definecolor{is_blue}{RGB}{59, 91, 167}
\definecolor{is_red}{RGB}{209, 73, 91} 
\definecolor{is_gray}{RGB}{100, 100, 100}
\definecolor{is_orange}{RGB}{230, 159, 0} 
\definecolor{is_black}{RGB}{255, 255, 255} 
\begin{document}

\maketitle

\begin{abstract}
While Conformer-Transducers offer state-of-the-art ASR performance, their excessive memory footprints create a bottleneck for on-device deployment. Conventional integer quantization is fundamentally constrained by a discrete grid, imposing a structural lower bound of 1 bit per parameter. To address this challenge, we propose LittleASR, a mixed-precision framework based on variable-rank binary decomposition. Guided by a gradient-aware sensitivity metric, LittleASR identifies and compresses non-critical layers to the sub-1-bit regime, pushing the limits of compression beyond the boundaries of standard quantization while maintaining a favorable trade-off between extreme memory reduction and recognition accuracy.
\end{abstract}

\section{Introduction}
End-to-end Automatic Speech Recognition (ASR), particularly the Conformer-Transducer \cite{graves2012sequence,gulati2020conformer}, has established new benchmarks in accuracy by combining the local feature extraction of CNNs with the global context modeling of Transformers \cite{kim2017joint,watanabe2017hybrid,chan2016listen,zhou2022efficient}. However, these models typically contain over 100 million parameters, creating a bottleneck for on-device inference where memory bandwidth and power consumption are strict constraints \cite{rathod2022multi}.

A critical challenge in Transducer compression is the uneven sensitivity of its components. While the Encoder acts as a robust feature extractor, the Predictor (Decoder) is autoregressive and highly susceptible to approximation errors. Consequently, prior works \cite{li2025towards, ding20224, gao2021extremely} typically adopt a conservative mixed-precision strategy: aggressively compressing the Encoder (e.g., 1--4 bits) while maintaining the sensitive Decoder at high precision (e.g., 4--16 bits) to prevent context collapse.

However, this strategy faces a fundamental compression deadlock in extreme on-device scenarios. Since the Decoder requires a high-precision budget to maintain stability, the only mathematical path to further reduce the total model footprint is to compress the Encoder beyond standard limits. Nevertheless, existing integer-based quantization methods are strictly bounded by a discrete grid, imposing a structural hard floor at 1-bit per weight. This rigid constraint makes the sub-1-bit regime (i.e., less than 1 bit per parameter) inaccessible, leaving the massive architectural redundancy of the Conformer Encoder unexploited. Consequently, even state-of-the-art 1-bit techniques~\cite{li2025towards} cannot provide further compression once this limit is reached, leaving the model size large for strictly memory constrained environments.

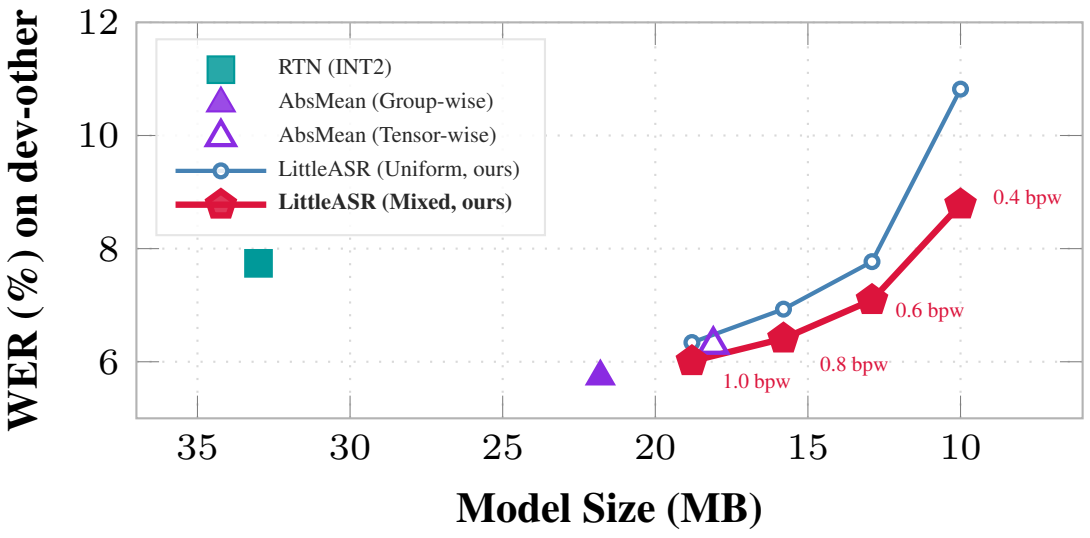
\begin{figure}[t]
    \centering
    \begin{tikzpicture}
    % --- Color Definitions ---
    \definecolor{myteal}{RGB}{0, 153, 153}      % RTN (Deep Teal)
    \definecolor{myviolet}{RGB}{138, 43, 226}   % AbsMean (Blue Violet)
    \definecolor{steelb}{RGB}{70, 130, 180}     % Uniform (Steel Blue)
    \definecolor{crimson}{RGB}{220, 20, 60}     % Mixed (Crimson Red)

    \begin{axis}[
        width=0.98\columnwidth,
        height=4.2cm, % 높이를 4.2cm (약 60% 수준)으로 설정
        xlabel={\textbf{Model Size (MB)}},
        ylabel={\textbf{WER (\%) on dev-other}},
        grid=both,
        grid style={dotted, gray!30},
        % X축 범위 축소 (RTN INT4 제거로 인해 60->40으로 축소 가능)
        xmin=6, xmax=37,
        ymin=5.0, ymax=12.0,
        % X축 방향 반전 (큰 메모리 -> 작은 메모리)
        x dir=reverse,
        % 축 스타일
        axis line style={gray!60},
        tick label style={font=\scriptsize},
        label style={font=\footnotesize},
        % 범례 스타일 (그래프 내부 좌측 하단 빈 공간 활용)
        legend style={
            at={(0.02,0.96)}, 
            anchor=north west, 
            font=\tiny, 
            nodes={scale=0.85, transform shape},
            draw=gray!20, 
            fill=white, 
            fill opacity=0.85,
            cells={anchor=west},
            row sep=-1.1pt
        },
    ]

    % ---------------------------------------------------------
    % 1. Baselines
    % ---------------------------------------------------------
    
    % RTN INT2 (33.0MB, 8.0%) - User Specified
    \addplot[
        only marks,
        mark=square*,
        mark size=2.5pt,
        color=myteal,
    ] coordinates {
        (33.0, 7.74)
    };
    \addlegendentry{RTN (INT2)}

    % AbsMean Group-wise (21.8MB, 5.74%)
    \addplot[
        only marks,
        mark=triangle*,
        mark size=3.0pt,
        color=myviolet,
    ] coordinates {
        (21.8, 5.74)
    };
    \addlegendentry{AbsMean (Group-wise)}

    % AbsMean Tensor-wise (18.1MB, 6.35%)
    \addplot[
        only marks,
        mark=triangle, % 구분을 위해 속이 빈 삼각형
        mark size=3.0pt,
        line width=0.8pt,
        color=myviolet,
    ] coordinates {
        (18.1, 6.30)
    };
    \addlegendentry{AbsMean (Tensor-wise)}

    % ---------------------------------------------------------
    % 2. Proposed Methods
    % ---------------------------------------------------------

    % LittleASR (Uniform, Ours) - SteelBlue 실선
    % Data: 1.0(18.8, 6.38), 0.8(15.8, 6.75), 0.6(12.9, 7.75), 0.4(10.0, 9.45)
    \addplot[
        color=steelb, 
        mark=*,
        mark options={fill=white, scale=0.6},
        thick,
    ] coordinates {
        (18.8, 6.34)
        (15.8, 6.93)
        (12.9, 7.77)
        (10.0, 10.82)
    };
    \addlegendentry{LittleASR (Uniform, ours)}

    % LittleASR (Mixed, Ours) - Crimson Red 강조
    % Data: 1.0(18.8, 6.09), 0.8(15.8, 6.38), 0.6(12.9, 7.01), 0.4(10.0, 8.93)
    \addplot[
        color=crimson, 
        mark=pentagon*,
        mark size=2.5pt,
        line width=1.2pt, 
    ] coordinates {
        (18.8, 6.01)
        (15.8, 6.41)
        (12.9, 7.09)
        (10.0, 8.78)
    };
    \addlegendentry{\textbf{LittleASR (Mixed, ours)}}

    % ---------------------------------------------------------
    % Annotations
    % ---------------------------------------------------------
    % RTN에 대한 추가 설명 (INT4 제거로 공간 확보됨)
    % \node[anchor=south, font=\tiny, color=myteal] at (axis cs:33.0, 8.0) {INT2};

    % BPW Labels for Ours (Mixed)
    \node[anchor=north east, font=\fontsize{4}{4}\selectfont, color=crimson, yshift=-1pt] at (axis cs:15.0, 6.19) {1.0 bpw};
    \node[anchor=north east, font=\fontsize{4}{4}\selectfont, color=crimson, yshift=-1pt] at (axis cs:11.8, 6.48) {0.8 bpw};
    \node[anchor=south west, font=\fontsize{4}{4}\selectfont, color=crimson, xshift=-1pt, yshift=-1pt] at (axis cs:12.5, 6.51) {0.6 bpw};
    \node[anchor=south west, font=\fontsize{4}{4}\selectfont, color=crimson, xshift=-1pt, yshift=-1pt] at (axis cs:9.3, 8.5) {0.4 bpw};

    \end{axis}
    \end{tikzpicture}
    \vspace{-1em}
    \caption{\textbf{Pareto Frontier of WER vs. Model Size.} Comparison on LibriSpeech dev-other. By utilizing SVD-based compression, LittleASR successfully achieves sub-1-bit model sizes while maintaining stable performance.}
    \label{fig:pareto_curve}
    \vspace{-2em}
\end{figure}
% To resolve this deadlock, we propose LittleASR, a mixed-precision framework enabled by Binary Low-Rank Decomposition \cite{golub1971singular}. We reframe the quantization problem not as selecting discrete integer points, but as optimizing a continuous rank variable. By decomposing weights into binary matrices controlled by a variable rank $r$, our method allows for fluid effective bit-width allocation ranging from 0.1 to 2.0 bits. We guide this allocation using a Hessian-Aware Sensitivity Metric, which automatically identifies that the Encoder can be compressed to the sub-1-bit regime without degradation, thereby freeing up the necessary budget for the sensitive Decoder.

To resolve this deadlock, we propose LittleASR, a mixed-precision framework utilizing LittleBit \cite{lee2025littlebit}, a binary low-rank decomposition technique. While previous methods apply this structure with uniform ranks for fixed-precision compression, we reframe the inner rank $r$ as a tunable parameter for layer-wise sensitivity. LittleASR dynamically adjusts $r$ to create a quasi-continuous spectrum of effective bit-widths (e.g., 0.1--2.0 bits), decoupling model size from the discrete quantization grid. This allocation is guided by a gradient-aware sensitivity metric, which assigns higher precision to the sensitive decoder while compressing the redundant encoder into the sub-1-bit regime, thereby optimizing performance for memory-constrained deployment.

Our contributions are summarized as follows:
\begin{enumerate}
    \item \textbf{Fine-Grained Mixed-Precision Framework:} We demonstrate that rank-adaptive binary decomposition allows for quasi-continuous bit allocation, enabling fine-grained control unavailable in discrete quantization schemes.
    \item \textbf{Gradient-Aware Allocation:} By leveraging gradient-guided layer-wise sensitivity, we identify that the Conformer Encoder exhibits greater redundancy, making it amenable to extreme compression, whereas the Decoder displays acute sensitivity, necessitating higher ranks to preserve context.
    \item \textbf{Robustness in Extreme Compression:} While our method performs comparably to uniform baselines at 1.0 bpw (WER 6.01\% vs. 6.34\%), it significantly widens the performance gap in the extreme compression regime (0.2--0.6 bpw), validating its efficacy for ultra-compact model deployment.
\end{enumerate}

\begin{figure}[t]
    \centering
    \resizebox{\columnwidth}{!}{
    \begin{tikzpicture}[
        font=\sffamily,
        >=Stealth,
        tensor_fp/.style={draw=is_blue!80, fill=is_blue!10, thick, rounded corners=1pt, drop shadow={opacity=0.15, shadow xshift=1pt, shadow yshift=-1pt}},
        tensor_bin/.style={
            draw=is_red!80, fill=white, pattern color=is_red!30, thick, rounded corners=1pt,
            drop shadow={opacity=0.15, shadow xshift=1pt, shadow yshift=-1pt}
        },
        lora_base_binary/.style={
            trapezium, 
            draw=is_red!80, fill=white, pattern color=is_red!30, thick, 
            rounded corners=1pt,
            align=center, 
            font=\small,
            drop shadow={opacity=0.15, shadow xshift=1pt, shadow yshift=-1pt}
        },
        lora_down_binary/.style={
            lora_base_binary,
            trapezium angle=70,      
            shape border rotate=270,  
            minimum height=1.05cm     
        },
        lora_up_binary/.style={
            lora_base_binary,
            trapezium angle=70,
            shape border rotate=90, 
            minimum height=1.05cm
        },
        scale_vec/.style={
            draw=is_blue!80, fill=is_blue!30, thick, rounded corners=0.5pt
        },
        tensor/.style={draw, fill=white, line width=0.8pt, align=center},
        binary/.style={tensor, fill=encblue!15, pattern=north west lines, pattern color=encblue!60},
        float/.style={tensor, fill=bitgold!30},
        arrow/.style={->, thick, color=gray!80!black},
        conn/.style={dotted, thick, color=gray!80!black},
        labeltext/.style={font=\bfseries\small, align=center}
    ]
    % --- 1. Original Dense Matrix (Ghost) ---
    % Height reduced from 3.5cm to 3.0cm to match the tighter layout
    % \node[tensor, dashed, color=gray!50, minimum height=3.0cm, minimum width=2.5cm, label=above:{\textcolor{gray}{Original Dense $\mathbf{W}$}}] (dense) at (0,0.2) {};
    \node[tensor_fp, minimum height=2.0cm, minimum width=2.0cm, label=above:{\textcolor{is_gray}{Original Dense}}] (dense) at (0,0) {};
    \node at (dense.center) {\Large$\mathbf{W}$};
    \node[color=gray, font=\scriptsize] at (0, -1.2) {$d_{out} \times d_{in}$};

    % Arrow implying decomposition
    \draw[->, ultra thick, encblue] (1.3, 0) -- (2.2, 0) node[midway, above, font=\bfseries\scriptsize] {Decompose};

    % --- 2. Proposed Structure (Compact Vertical Layout) ---
    \begin{scope}[shift={(4.0, 0)}]
        \node[scale_vec, minimum height=1.9cm, minimum width=0.2cm, right=1.5cm of dense, label=below:{\textcolor{is_gray}{\scriptsize $d_{out}$}}] (h_fp) {$h$};
        % \node[anchor=south, font=\scriptsize] at (0.4, -0.8) {$r$};
        \node[lora_down_binary, right=0.1cm of h_fp] (U_fp) {};
        \node at (U_fp.center) {$\mathbf{U}_b$};
        \node[scale_vec, minimum height=1.05cm, minimum width=0.2cm, right=0.1cm of U_fp, label={[yshift=0.45cm]above:{\textcolor{is_gray}{Binary Low-Rank}}}, label=below:{\textcolor{is_gray}{\scriptsize $r$}}] (l_fp) {$l$};
        % \node[anchor=south, font=\scriptsize] at (0.4, -0.8) {$r$};
        \node[lora_up_binary, right=0.1cm of l_fp] (Vt_fp) {};
        \node at (Vt_fp.center) {$\mathbf{V}_b$};
        \node[scale_vec, minimum height=1.9cm, minimum width=0.2cm, right=0.1cm of Vt_fp, label=below:{\textcolor{is_gray}{\scriptsize $d_{in}$}}] (g_fp) {$g$};
        % \node[anchor=south, font=\scriptsize] at (0.4, -0.8) {$r$};

        % \node[below=0.1cm of l_fp, font=\bfseries\scriptsize, color=decured, align=left] {Rank Control\\(FP16)};

    \end{scope}
    \matrix [
        anchor=north west,          
        row sep=0.15cm,             
        column sep=0.08cm,           
        inner sep=0cm,            
        nodes={anchor=center},
        ampersand replacement=\&
    ] at (0.3, -1.6) {             
        \node[tensor_fp, minimum size=0.2cm](legend_tfp) {}; \&
        \node[label_txt, anchor=west, font=\scriptsize, right=0cm of legend_tfp] {: FP16 Tensor}; \&
        
        \node[scale_vec, minimum height=0.2cm, minimum width=0.2cm](legend_sv) {}; \& 
        \node[label_txt, anchor=west, font=\scriptsize, right=0cm of legend_sv] {: FP16 Vector}; \&
                
        \node[tensor_bin, minimum size=0.2cm](legend_tb) {}; \& 
        \node[label_txt, anchor=west, font=\scriptsize, right=0cm of legend_tb] {: Binary Tensor ($\pm 1$)}; \\
    };

    \end{tikzpicture}
    }
    
    \caption{\textbf{Architecture of LittleASR (Binary SVD).} We replace the weight matrix $\mathbf{W}$ with a product of two low-rank binary matrices ($\mathbf{U}_b, \mathbf{V}_b^\top$) and floating-point scalers ($\mathbf{g, h, \ell}$). By varing rank $r$, we enable sub-1-bit compression.}
    \label{fig:binary_svd}
    \vspace{-1.5em}
\end{figure}
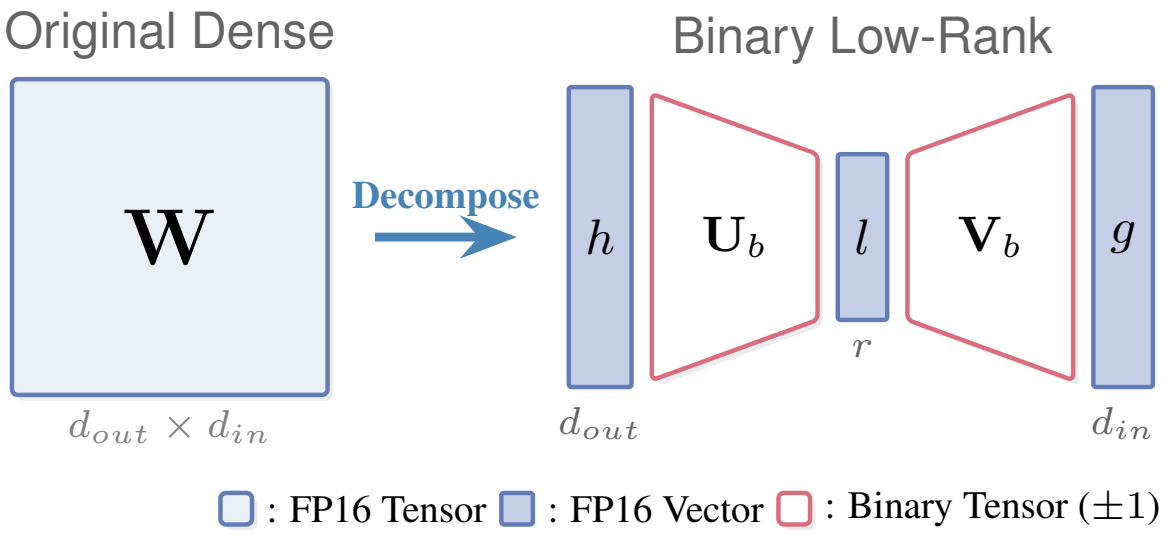

% --- Color Definitions for Professional Look ---
\definecolor{encblue}{RGB}{0, 90, 180}   % Encoder Blue (Low Sensitivity)
\definecolor{decred}{RGB}{180, 20, 40}    % Decoder Red (High Sensitivity)
\definecolor{ourorange}{RGB}{230, 120, 0} % Ours Method Orange
\definecolor{rtngray}{RGB}{100, 100, 100} % RTN Gray
\definecolor{bitgold}{RGB}{220, 180, 50}  % Bit/Scale Gold

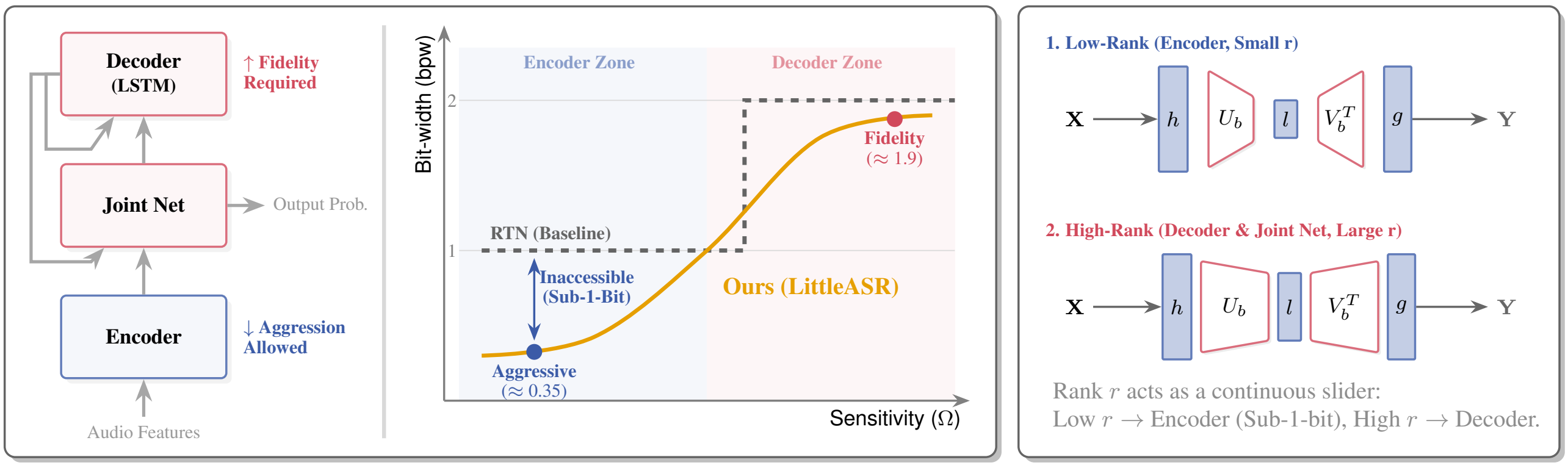
\begin{figure*}[t]
    \centering
    \resizebox{\textwidth}{!}{ 
        \begin{tikzpicture}[
            font=\sffamily\footnotesize,
            >=Stealth,
            % Styles for matrices
            basic_block/.style={
                rectangle, rounded corners=2pt, draw=gray!60, fill=white,
                thick, align=center, inner sep=6pt, font=\footnotesize\bfseries,
                drop shadow={opacity=0.1}
            },
            process_box/.style={
                rectangle, draw=is_gray, thick, fill=white, rounded corners=3pt,
                minimum height=0.8cm, align=center, font=\scriptsize\bfseries, drop shadow
            },
            enc_block/.style={basic_block, draw=is_blue!80, fill=is_blue!5},
            dec_block/.style={basic_block, draw=is_red!80, fill=is_red!5},
            joint_block/.style={basic_block, fill=gray!5},
            lora_base_binary/.style={
                trapezium, 
                draw=is_red!80, fill=white, pattern color=is_red!30, thick, 
                rounded corners=1pt,
                align=center, 
                font=\small,
                drop shadow={opacity=0.15, shadow xshift=1pt, shadow yshift=-1pt}
            },
            lora_down_binary/.style={
                lora_base_binary,
                trapezium angle=70,      
                shape border rotate=270,  
                minimum height=0.8cm     
            },
            lora_up_binary/.style={
                lora_base_binary,
                trapezium angle=70,
                shape border rotate=90, 
                minimum height=0.8cm
            },
            scale_vec/.style={
                draw=is_blue!80, fill=is_blue!30, thick, rounded corners=0.5pt
            },
            mat/.style={draw, fill=white, inner sep=0pt, outer sep=0pt, line width=0.8pt},
            binmat/.style={mat, fill=encblue!10, pattern=north west lines, pattern color=encblue!30},
            scalevar/.style={draw, circle, fill=bitgold!40, inner sep=1pt, minimum size=0.5cm},
            scalemat/.style={mat, fill=bitgold!40},
            gridmat/.style={mat, fill=gray!10},
            signmat/.style={mat, fill=white, pattern=north west lines, pattern color=gray!50},
            scalemat/.style={mat, fill=bitgold!30},
            % Styles for text labels
            sectionlabel/.style={font=\sffamily\bfseries\small, align=center},
            captiontext/.style={font=\sffamily\scriptsize, align=center, text=gray!40!black},
            arrow/.style={->, thick, color=gray!80!black},
            flow_arrow/.style={->, line width=1.2pt, color=gray!70},
            labeltext/.style={font=\bfseries\small, align=center}
        ]
        % =================================================================================
        % PANEL 1: SENSITIVITY ANALYSIS (LEFT)
        % =================================================================================
        \begin{scope}[shift={(0, -0.4)}]
            % Nodes
            \node[dec_block, minimum height=1.1cm, minimum width=2.2cm] (dec) at (-4, 4.75) {Decoder\\\scriptsize(LSTM)}; % \\\scriptsize(High Sens.)
            \node[dec_block, minimum height=1.1cm, minimum width=2.2cm] (joint) at (-4, 3.0) {Joint Net};
            \node[enc_block, minimum height=1.1cm, minimum width=2.2cm] (enc) at (-4, 1.25) {Encoder};
            \node[font=\scriptsize, text=gray!80, below=0.5cm of enc] (audio) {Audio Features};
            \node[font=\scriptsize, text=gray!80, right=0.5cm of joint] (output) {Output Prob.};
            % Connections
            \draw[flow_arrow] (audio) -- (enc);
            \draw[flow_arrow] (enc) -- (joint);
            \draw[flow_arrow] (joint) -- (dec);
            \draw[flow_arrow] (joint) -- (dec);
            
            \draw[flow_arrow] (dec) -- (-5.3, 4.75) -- (-5.3, 3.75) -- (-4.7, 3.75) -- (dec);
            \draw[flow_arrow] (dec) -- (-5.5, 4.75) -- (-5.5, 2.25) -- (-4.7, 2.25) -- (joint);
            \draw[flow_arrow] (joint) -- (output);

            % Indicators
            \node[right=0.1cm of dec, text=is_red, font=\bfseries\scriptsize, align=left] {$\uparrow$ Fidelity\\Required};
            \node[right=0.1cm of enc, text=is_blue, font=\bfseries\scriptsize, align=left] {$\downarrow$ Aggression\\Allowed};
        \end{scope}
        % \draw[gray!20, line width=1pt] (-1.5, 0) -- (-1.5, 4.8);
        \draw[gray!30, line width=1.5pt] (-0.8, -0.5) -- (-0.8, 5.0);
        \begin{scope}[local bounding box=leftpanel]        
            % Encoder Zone (Low Sensitivity)
            \fill[is_blue!5] (0.2, 0) rectangle (3.5, 4.7);
            \node[is_blue!60, font=\bfseries\scriptsize, anchor=north] at (1.8, 4.7) {Encoder Zone};
            
            % Decoder Zone (High Sensitivity)
            \fill[is_red!5] (3.5, 0) rectangle (6.8, 4.7);
            \node[is_red!60, font=\bfseries\scriptsize, anchor=north] at (5.1, 4.7) {Decoder Zone};
    
            % Axes
            \draw[->, thick, gray] (0,0) -- (7.0,0) node[below, black, anchor=north east] {Sensitivity ($\Omega$)};
            \draw[->, thick, gray] (0,0) -- (0,5.0) node[above, rotate=90, anchor=south east, black] {Bit-width (bpw)};
    
            % Grid Y-axis
            \foreach \y/\lbl in {2.0/1, 4.0/2} {
                \draw[gray!30] (0.2, \y) -- (6.8, \y);
                \node[left, font=\scriptsize, gray] at (0.28,\y) {\lbl};
            }
    
            % --- RTN (Discrete Step Function) ---
            % It floors at 2-bit even for low sensitivity
            \draw[is_gray, ultra thick, dashed] (0.5, 2.0) -- (4.0, 2.0) -- (4.0, 4.0) -- (6.8, 4.0);
            \node[is_gray, font=\bfseries\scriptsize, anchor=south west] at (0.5, 2.0) {RTN (Baseline)};
                
            % --- LittleASR (Continuous Curve) ---
            % Shows smooth adaptation from low to high
            \draw[is_orange, line width=1.5pt] plot [smooth, tension=0.6] coordinates {
                (0.5, 0.6) (2.0, 0.85) (3.5, 2.0) (5.0, 3.5) (6.5, 3.8)
            };
            
            \node[is_orange, font=\bfseries\small, anchor=west] at (3.6, 1.5) {Ours (LittleASR)};

            % The "Inaccessible" Gap
            \draw[<->, is_blue, thick] (1.2, 0.8) -- (1.2, 1.9);
            \node[is_blue, font=\bfseries\scriptsize, align=center] at (1.9, 1.5) {Inaccessible\\(Sub-1-Bit)};

            % Key Points
            \fill[is_blue] (1.2, 0.65) circle (3pt);
            \node[below, font=\scriptsize, align=center, text=is_blue] at (1.2, 0.6) {\textbf{Aggressive}\\($\approx$ 0.35)};
            
            \fill[is_red] (6.0, 3.75) circle (3pt);
            \node[below, font=\scriptsize, align=center, text=is_red] at (6.0, 3.7) {\textbf{Fidelity}\\($\approx$ 1.9)};
    
            % Title
        \end{scope}

        % \draw[gray!30, line width=1.5pt] (7.5, -0.5) -- (7.5, 5.0);
        \node[anchor=south, font=\bfseries\small] at (0.5, -1.5) {(a) Sensitivity-Guided Allocation};
        \node[anchor=south, font=\bfseries\small] at (11, -1.5) {(b) Variable-Rank Decomposition};

    % =================================================================================
    % PANEL B: STRUCTURAL COMPARISON (RIGHT)
    % Showing Unified Structure with Variable Rank
    % =================================================================================
    % \node[anchor=south, font=\bfseries\small] at (3.5, 4.6) {(b) Structural Comparison};

    \begin{scope}[shift={(7.9, 0.25)}]
        \node[anchor=north west, font=\small, text=gray!90, align=left, inner sep=0pt] at (0.2, 0.0) {
            Rank $r$ acts as a continuous slider:\\
            Low $r \to$ Encoder (Sub-1-bit), High $r \to$ Decoder.
        };
        % -----------------------------------------------------------------
        % Top: Conventional RTN (Rigid)
        % -----------------------------------------------------------------
        % \node[anchor=west, font=\scriptsize\bfseries, text=failred] at (0, 4.5) {1. Existing: Fixed Int (RTN)};
        
        % \node[gridmat, minimum width=3.0cm, minimum height=1.2cm] (rtn_mat) at (3.5, 3.5) {};
        % \draw[step=0.3cm, failred!20, thin] (rtn_mat.south west) grid (rtn_mat.north east);
        % \node at (rtn_mat.center) {$\mathbf{W}_{int}$};
        
        % % I/O
        % \draw[arrow] (1.5, 3.5) node[left] {$\mathbf{X}$} -- (rtn_mat);
        % \draw[arrow] (rtn_mat) -- (5.5, 3.5) node[right] {$\mathbf{Y}$};
        
        % % Description
        % \node[anchor=north, align=center, font=\scriptsize, text=gray] at (7.4, 3.8) {
        %     Restricted to \{2, 3, 4\} bits\\
        %     \textbf{Cannot represent Sub-1-Bit}
        % };

        % -----------------------------------------------------------------
        % Bottom: Ours LittleBit (Variable Rank)
        % -----------------------------------------------------------------
        \node[anchor=west, font=\scriptsize\bfseries, text=is_blue] at (0, 4.5) {1. Low-Rank (Encoder, Small r)};

        % Input X
        \node (x_in) at (0.5, 3.5) {$\mathbf{X}$};

        \node[scale_vec, minimum height=0.5cm, minimum width=0.2cm, right=2.4cm of x_in] (l_fin) {$l$};
        \node[lora_down_binary, minimum height=0.6cm, trapezium angle=60, left=0.25cm of l_fin] (U_fin) {};
        \node at (U_fin.center) {$U_b$};
        \node[scale_vec, minimum height=1.4cm, minimum width=0.2cm, left=0.25cm of U_fin] (h_fin) {$h$};
        \node[lora_up_binary, minimum height=0.6cm, trapezium angle=60, right=0.25cm of l_fin] (Vt_fin) {};
        \node at (Vt_fin.center) {$V_b^T$};
        \node[scale_vec, minimum height=1.4cm, minimum width=0.2cm, right=0.25cm of Vt_fin] (g_fin) {$g$};
        \draw[arrow] (x_in) -- (h_fin);
        \draw[arrow] (g_fin) -- (6.0, 3.5) node[right] {$\mathbf{Y}$};
        \node[anchor=west, font=\scriptsize\bfseries, text=is_red] at (0, 2.0) {2. High-Rank (Decoder \& Joint Net, Large r)};

        \node (x_in2) at (0.5, 1) {$\mathbf{X}$};

        \node[scale_vec, minimum height=0.9cm, minimum width=0.2cm, right=2.45cm of x_in2] (l_fin2) {$l$};
        \node[lora_down_binary, minimum height=0.9cm, trapezium angle=80, left=0.1cm of l_fin2] (U_fin2) {};
        \node at (U_fin2.center) {$U_b$};
        \node[scale_vec, minimum height=1.4cm, minimum width=0.2cm, left=0.1cm of U_fin2] (h_fin2) {$h$};
        \node[lora_up_binary, minimum height=0.9cm, trapezium angle=80, right=0.1cm of l_fin2] (Vt_fin2) {};
        \node at (Vt_fin2.center) {$V_b^T$};
        \node[scale_vec, minimum height=1.4cm, minimum width=0.2cm, right=0.1cm of Vt_fin2] (g_fin2) {$g$};
        \draw[arrow] (x_in2) -- (h_fin2);
        \draw[arrow] (g_fin2) -- (6.0, 1.0) node[right] {$\mathbf{Y}$};

    \end{scope}

    \begin{scope}[on background layer]
        \coordinate (lefttopcorner) at (-5.5, 4.9);
        \coordinate (rightbottomcorner) at (7, -0.4);
        \node[process_box, fit=(lefttopcorner)(rightbottomcorner), fill=white, rounded corners, inner sep=10pt] (highlight_sga) {};

        \coordinate (lefttopcorner2) at (8, 4.9);
        \coordinate (rightbottomcorner2) at (14.5, -0.4);
        \node[process_box, fit=(lefttopcorner2)(rightbottomcorner2), fill=white, rounded corners, inner sep=10pt] (highlight_sga) {};
    \end{scope}
    
    \end{tikzpicture}            
  }
  % \caption{\textbf{Overview of the LittleASR framework.} \textbf{(a) Sensitivity-Guided Allocation:} Unlike standard quantization (RTN) constrained by discrete integer grids, our continuous rank adaptation unlocks the sub-1-bit regime for the robust Encoder while allocating high precision to the sensitive Decoder. \textbf{(b) Variable-Rank Decomposition:} The rank $r$ acts as a continuous precision controller. By modulating $r$ within the binary factorization, the framework seamlessly transitions between aggressive compression (low-rank) and high-fidelity reconstruction (high-rank), effectively decoupling model size from the 1-bit structural limit.}
  \vspace{-1em}
    \caption{\textbf{Overview of LittleASR.} \textbf{(a) Sensitivity-Guided Allocation:} Unlike discrete RTN, our continuous rank adaptation unlocks the sub-1-bit regime for the robust Encoder while allocating high precision to the sensitive Decoder. \textbf{(b) Variable-Rank Decomposition:} Rank $r$ acts as a continuous precision controller within binary factorization, seamlessly transitioning between aggressive compression and high-fidelity reconstruction, effectively decoupling model size from the 1-bit limit.}
  \label{fig:main_arch}
  \vspace{-1.5em}
\end{figure*}

\section{Method}

\subsection{Enabling Sub-1-Bit ASR via Binary Decomposition}
\label{sec:method_decomp}

To overcome the memory bottleneck where standard quantization is bounded by 1 bit, we propose redesigning the Conformer's linear transformations (including pointwise convolutions~\cite{hua2018pointwise} and LSTM~\cite{hochreiter1997long} projections). Targeting these linear projections that dominate the parameter count, we employ the Variable-Rank Binary Decomposition framework introduced in LittleBit~\cite{lee2025littlebit}. While originally formulated for Large Language Models, we identify that its quasi-continuous rank allocation offers a novel solution to the compression deadlock in ASR by decoupling the model size from the discrete quantization grid.

\textbf{Decomposed Architecture:} 
Following the LittleBit framework \cite{lee2025littlebit}, instead of storing a dense weight matrix $\mathbf{W} \in \mathbb{R}^{d_{out} \times d_{in}}$, we adopt a decomposed representation where the weight is approximated by the product of low-rank binary factors and learnable full-precision scales. Specifically, we leverage the binary factors $\mathbf{U}_b \in \{\pm 1\}^{d_{out} \times r}$ and $\mathbf{V}_b \in \{\pm 1\}^{d_{in} \times r}$ as the signs of latent floating-point matrices. 
To compensate for the quantization error and preserve the high dynamic range of speech features, we incorporate three distinct scaling vectors: row scale $\mathbf{h} \in \mathbb{R}^{d_{out}}$, column scale $\mathbf{g} \in \mathbb{R}^{d_{in}}$, and a crucial \textit{latent scale} $\boldsymbol{\ell} \in \mathbb{R}^{r}$. The latent scale $\boldsymbol{\ell}$ is particularly significant in our strategy as it addresses the factorization structure by learning the relative importance of each binary basis vector.

The approximate weight matrix $\tilde{W}$ is constructed as:
\begin{equation}
    \mathbf{W} \approx \tilde{\mathbf{W}} = \text{diag}(\mathbf{h}) \mathbf{U}_b \text{diag}(\boldsymbol{\ell}) \mathbf{V}_b^\top \text{diag}(\mathbf{g})
    \label{eq:binary_decomp}
\end{equation}
where $\text{diag}(\cdot)$ constructs a diagonal matrix from a vector. To allow for gradient-based optimization of the discrete binary factors, we employ the Straight-Through Estimator (STE)~\cite{bengio2013estimating} during backpropagation. Note that pointwise convolutions and LSTM gate projections are mathematically equivalent to linear transformations. By reformulating these modules as standard matrix multiplications, we enable the seamless application of this decomposition.

\textbf{Efficient Forward Pass:} 
A key advantage of integrating this structure into the Conformer is that explicitly reconstructing the dense $\tilde{\mathbf{W}}$ is unnecessary during inference. Given an input $\mathbf{X} \in \mathbb{R}^{seq \times d_{in}}$, the output $\mathbf{Y}$ can be computed efficiently using only binary matrix multiplications and element-wise scaling operations:
\begin{equation}
    \mathbf{Y} = \mathbf{X}\tilde{\mathbf{W}}^\top = \left( \left( \left( (\mathbf{X} \odot \mathbf{g}) \mathbf{V}_b \right) \odot \boldsymbol{\ell} \right) \mathbf{U}_b^\top \right) \odot \mathbf{h}
\end{equation}
where $\odot$ denotes element-wise multiplication with broadcasting. This formulation replaces a large high-precision GEMM with two smaller binary GEMMs, significantly reducing memory bandwidth consumption, which is the primary bottleneck in edge ASR inference.

\textbf{From Rigid Bits to Fine-Grained Ranks:} 
Crucially, the effective bits per weight (bpw) is governed by the rank $r$, rather than a discrete bit-width. Unlike integer quantization restricted to discrete steps (e.g., 1, 2 bits), varying $r$ allows for highly granular bit-width allocation (e.g., 1.2, 0.1 bpw). We exploit this property to implement a Gradient-Aware Mixed-Precision strategy. By treating $r$ as a continuous control variable, our method enables the fine-grained compression of the Encoder layers to the sub-1-bit regime ($r \ll \min(d_{in}, d_{out})$), thereby creating the necessary memory budget to preserve the sensitive Decoder.

\begin{algorithm}[b]
\small 
\caption{LittleASR Allocation Algorithm}
\label{alg:optimization}
\begin{algorithmic}[1]
\REQUIRE Model $\mathcal{M}$, Target Bit $B_{target}$, Calib Data $\mathcal{D}_{cal}$, Iterations $T$, $\lambda_1$, $\lambda_2$
\STATE \textbf{Phase 1 (Calibration):} Compute sensitivity $\Omega^{(l)}$ using accumulated squared gradients on $\mathcal{D}_{cal}$ and normalize.
\STATE \textbf{Phase 2 (Differentiable Search):} Initialize continuous bit vector $\mathbf{b} \leftarrow B_{target}$.
\FOR{$t = 1$ to $T$}
    \STATE $\mathcal{L} \leftarrow \lambda_1 |\text{Avg}(\mathbf{b}) - B_{target}| + \lambda_2 \sum_l \Omega^{(l)} (b_{max}^{(l)} - b_l)$
    \STATE Update $\mathbf{b}$ via Adam optimizer to minimize $\mathcal{L}$.
    \STATE Project $\mathbf{b}$ to range $[b_{min}, b_{max}^{(l)}]$.
\ENDFOR
\STATE \textbf{Phase 3 (Exact Budget Matching):} 
\STATE Find scalar shift $\delta^*$ via binary search to satisfy:
\STATE \quad $\sum N_l \cdot \text{clamp}(b_l + \delta^*) \approx N_{total} \cdot B_{target}$
\RETURN Ranks $\mathbf{r}$ mapped from final bits $\text{clamp}(\mathbf{b} + \delta^*)$.
\end{algorithmic}
\end{algorithm}

\subsection{Sensitivity-Aware Rank Optimization}
\label{sec:optimization}

Formally, our goal is to find the optimal rank configuration $\mathbf{r} = \{r_1, \dots, r_L\}$ that minimizes the model size while maximizing performance.

\textbf{Gradient-Based Sensitivity Prior:}
To guide this optimization, we first quantify the layer-wise sensitivity. Following prior quantization studies~\cite{chauhan2024training, kang2025genptq,yao2021hawq,shen2020q}, we adopt a gradient-based metric under the assumption that layers with larger gradient magnitudes are more sensitive to quantization noise. 

To quantify layer-wise sensitivity, we compute the mean squared gradient across all parameters within each layer. For a layer $l$ containing $N_l$ parameters, the sensitivity score $\Omega^{(l)}$ is defined as:

\begin{equation}
    \Omega^{(l)} = \frac{1}{N_l} \sum_{i=1}^{N_l} \left( \frac{\partial \mathcal{L}_{task}}{\partial w_i^{(l)}} \right)^2
\end{equation}
where $w_i^{(l)}$ denotes the $i$-th parameter of the layer. This sensitivity metric empirically reveals that the Encoder layers exhibit significantly lower sensitivity compared to the Decoder layers.

\textbf{Differentiable Rank Search:}
Leveraging this sensitivity map, we formulate bit allocation as a continuous optimization problem. We adopt the sensitivity-regularized allocation framework recently proposed by GenPTQ~\cite{kang2025genptq}, which minimizes the following mixed-precision objective:
\begin{equation}
    \mathcal{L}_{total} = \lambda_1 \left| \frac{1}{L}\sum_{l=1}^L b_l - B_{target} \right| + \lambda_2 \sum_{l=1}^L \Omega^{(l)} (b_{max}^{(l)} - b_l)
\end{equation}

The first term enforces the global average bit-width to converge to the target budget $B_{target}$. The second term, weighted by $\Omega^{(l)}$, penalizes rank reduction in sensitive layers. In contrast to GenPTQ, which ultimately rounds these optimized values to rigid integers, we map $b_l$ directly to the fine-grained inner rank $r_l$ to entirely bypass the discretization penalty. Following Algorithm~\ref{alg:optimization}, we optimize the effective bit-widths $b_l$ to minimize this objective using the Adam optimizer on a tiny calibration set. Once the optimal rank configuration is determined, we fine-tune the allocated model using Quantization-Aware Training (QAT)~\cite{jacob2018quantization}.

\textbf{Exact Budget Satisfaction:}
Since the soft constraint in $\mathcal{L}_{total}$ does not guarantee strict adherence to the hardware memory limit, we apply a post-optimization calibration. We solve for a scalar shift $\delta^*$ via binary search to satisfy the hard budget constraint:
\begin{equation}
    \sum_{l=1}^L N_l \cdot \mathcal{P}_{\mathcal{S}_l}(b_l^* + \delta^*) = N_{total} \cdot B_{target}
\end{equation}
where $\mathcal{P}_{\mathcal{S}_l}(\cdot)$ is the projection operator that clips values onto the feasible set $\mathcal{S}_l = [b_{min}, b_{max}^{(l)}]$. This step leverages our continuous rank property to ensure the final model size matches the target (\textit{e.g.}, 20MB) with negligible margin of error, a capability lacking in discrete quantization methods.

\section{Experiments}

\subsection{Experimental Setup}
\label{sec:setup}
We apply weight-only QAT to the Conformer-Transducer Large\footnote{STT En Conformer-Transducer Large LibriSpeech (v1.9.0) checkpoints, available via the NVIDIA NGC catalog.} (120M parameters) based on NVIDIA NeMo \cite{kuchaiev2019nemo}. The model is trained for 100 epochs on 8 A100 GPUs using a cosine annealing scheduler (LR $5.0 \times 10^{-4}$), with checkpoint selection based on dev-other WER. For quantization, we target parameter-heavy pointwise convolutions, LSTM projections, and linear layers for extreme compression, while Conv2d layers are quantized to 4-bit via Round-to-Nearest (RTN) to further enhance compression rates. Lightweight modules, such as depthwise convolutions and embedding layers, remain in FP16. For the rank optimization, we set the penalty weights to $\lambda_1=100$ and $\lambda_2=1$, heavily penalizing the size objective to strictly enforce the target memory footprint. We use 80 calibration utterances to calculate layer sensitivity. We report Word Error Rate (WER) on LibriSpeech \cite{panayotov2015librispeech} and model size (MB). LittleASR is compared against the following baselines: 1) FP32 (Full Precision), 2) RTN (Round-to-Nearest), 3) AbsMean \cite{rybakov2024usm} with group-wise and tensor-wise scaling.

\begin{table}[h]
    \caption{Main results on LibriSpeech. We compare our LittleASR framework against existing quantization methods. We evaluate two configurations of LittleASR: uniform rank (constant compression) and gradient-aware mixed rank (sensitivity-guided rank optimization).}
    \label{tab:main_results}
    \centering
    \setlength{\tabcolsep}{2.5pt} 
    \resizebox{\columnwidth}{!}{
    \begin{tabular}{l c c c c c c c}
        \toprule
        \multirow{2}{*}{\textbf{Method}} & \textbf{Configura-} & \textbf{W-} & \textbf{Size} & \textbf{Dev} & \textbf{Dev} & \textbf{Test} & \textbf{Test} \\
         & \textbf{tion} & \textbf{Bit} & \textbf{(MB)} & \textbf{Other} & \textbf{Clean} & \textbf{Other} & \textbf{Clean} \\
        \midrule
        \midrule
        Baseline & - & 32.0 & 481.6 & 4.77 & 2.12 & 5.03 & 2.31 \\
        RTN & INT4 channel-wise & 4.0 & 62.3 & 5.05 & 2.21 & 5.34 & 2.30 \\
        RTN & INT2 channel-wise & 2.0 & 33.0 & 7.08 & 2.93 & 7.30 & 3.04 \\
        AbsMean \cite{rybakov2024usm} & \shortstack{Group-wise (size 64)} & 1.0 & 21.8 & 5.74 & 2.31 & 5.77 & 2.53 \\
        AbsMean \cite{rybakov2024usm} & Tensor-wise & 1.0 & 18.1 & 6.30 & 2.62 & 6.30 & 2.77 \\
        \midrule
        \midrule
        % --- LittleASR Section (Merged) ---
        \multirow{10}{*}{\textbf{LittleASR (Ours)}} & \multirow{5}{*}{\shortstack{Uniform\\Rank}} 
         & 1.0 & 18.8 & 6.34 & 2.56 & 6.38 & 2.63 \\
         & & 0.8 & 15.8 & 6.93 & 2.67 & 6.83 & 2.87 \\
         & & 0.6 & 12.9 & 7.77 & 3.06 & 7.95 & 3.22 \\
         & & 0.4 & 10.0 & 10.82 & 5.05 & 11.07 & 5.08 \\
         & & 0.2 & 7.1 & 16.69 & 7.77 & 16.44 & 8.00 \\
        \cmidrule{2-8}
        % --- Gradient-Aware Mixed Rank Section ---
         & \multirow{5}{*}{\shortstack{\textbf{Gradient-Aware}\\\textbf{Mixed Rank}}} 
         & \textbf{1.0} & 18.8 & 6.01 & 2.36 & 6.12 & 2.63 \\
         & & \textbf{0.8} & 15.8 & 6.41 & 2.57 & 6.58 & 2.70 \\
         & & \textbf{0.6} & 12.9 & 7.09 & 2.84 & 7.05 & 2.94 \\
         & & \textbf{0.4} & 10.0 & 8.78 & 3.26 & 8.75 & 3.57 \\
         & & \textbf{0.2} & 7.1 & 15.19 & 6.29 & 15.15 & 6.43 \\
        \bottomrule
    \end{tabular}
    
    }
    \vspace{-2em}
\end{table}

\subsection{Main Results} % : Unlocking the Sub-1-Bit Regime
Table \ref{tab:main_results} compares the performance of LittleASR against standard quantization baselines. To rigorously evaluate our framework, we investigate two allocation strategies: uniform rank (fixed effective bit-width across all target layers) and gradient-aware mixed rank (sensitivity-guided optimization).

Standard quantization methods, such as RTN and AbsMean, exhibit robust performance within their operational range (e.g., 4-bit or 1-bit) using QAT. However, these methods encounter a fundamental structural boundary: they are strictly bounded by the discrete integer grid ($w \in \{-1, +1\}$). This creates a hard floor at 1-bit per weight, making it mathematically impossible to reduce the model size further, regardless of hardware constraints. Consequently, existing integer-based methods cannot service extreme compression scenarios (e.g., $<$ 10MB) where fractional bit-widths are required.

In contrast, LittleASR overcomes this discretization bottleneck by reparameterizing quantization as a continuous rank optimization problem. For instance, the uniform rank configuration at 0.8 bpw achieves 6.93\% WER on dev-other, outperforming the INT2 RTN baseline (7.08\%) despite a 2$\times$ reduction in model size (33.0MB $\rightarrow$ 15.8MB). This demonstrates the intrinsic efficiency of our binary decomposition, which provides a viable compression trajectory into the sub-1-bit regime, a region inaccessible to integer baselines. Furthermore, the gradient-aware mixed rank strategy significantly extends the Pareto frontier by aggressively diverting the bit budget from the redundant Encoder to reinforce the sensitive Decoder. Notably, at 1.0 bpw, the mixed strategy achieves a WER of 6.01\% on dev-other, outperforming the Tensor-wise AbsMean baseline (6.30\%). LittleASR unlocks the sub-1-bit regime, a compression level structurally inaccessible to conventional integer quantization. While standard 1-bit methods (e.g., AbsMean) are strictly bounded by the 1-bit floor, our variable-rank approach breaks this limit, pushing the memory footprint to 7.1MB (0.2 bpw) where integer baselines physically cannot operate.

\subsection{Analysis of Bit Allocation Strategy}
\label{sec:analysis}

\begin{figure}
    \centering
    \includegraphics[width=1\linewidth]{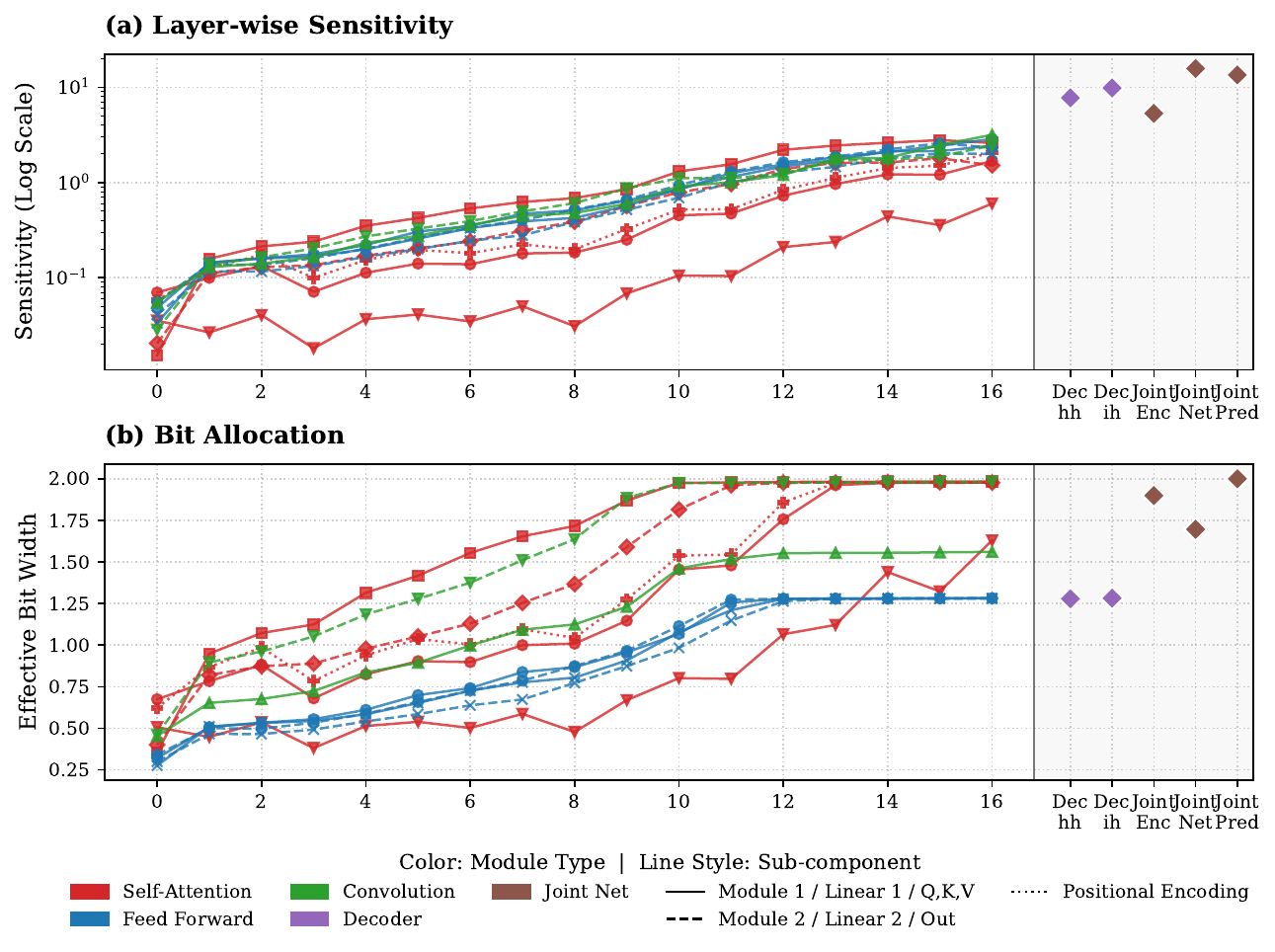}
    \vspace{-1em}
    \caption{Visualization of the learned bit allocation. The proposed metric automatically allocates high precision to the sensitive Decoder, while aggressively compressing the robust Encoder to sub-1-bit precision.}
    \label{fig:sensitivity}
    \vspace{-1em}
\end{figure}

Figure \ref{fig:sensitivity} visualizes the layer-wise sensitivity and corresponding bit-width allocation derived by LittleASR, revealing a clear structural hierarchy exploited by our optimizer. Globally, a sharp contrast exists between the acoustic encoder and prediction network. Early Encoder layers are aggressively compressed (0.3--0.4 bpw) due to their low sensitivity to quantization noise. Conversely, the prediction network retains high precision: the Joint Network receives $\approx$2.0 bpw, and the Decoder LSTM is allocated 1.25 bpw. Because we concatenate the four gate weights ($W_{ii}, W_{if}, W_{ig}, W_{io}$) for decomposition, this 1.25 bpw effectively represents the structural full-rank limit. This full-capacity assignment confirms the autoregressive core allows minimal compression compared to the robust encoder.

Within the Encoder, a depth-wise progression is evident: allocated rank gradually increases as the network deepens (Layer 0: $\sim$0.3 bpw $\rightarrow$ Layer 16: $\sim$1.5 bpw). This correlates with the speech processing hierarchy, where deeper layers encoding abstract semantic information necessitate higher fidelity than shallow layers processing raw spectra.

Finally, our method captures micro-level granularity. In Self-Attention layers (e.g., Layer 10), the Value projection ($W_v$) consistently receives significantly higher precision ($\approx$1.9 bpw) than Key/Query projections ($W_k, W_q \approx$ 0.1--0.8 bpw). Functionally, this suggests that while routing logic ($W_k, W_q$) is robust to approximation, the content payload ($W_v$) demands higher precision to maintain representation quality.

\subsection{Ablation Study: Impact of Decoder Fidelity}
\label{sec:ablation_decoder}

To isolate the impact of component-wise precision, we conducted a controlled experiment fixing the total model size to 10MB (0.4 bpw). We compare three allocation strategies with varying precision distributions between the Encoder and Decoder. As shown in Table~\ref{tab:ablation_priority}, the inverse priority configuration consistently underperforms the uniform baseline, exhibiting a noticeable degradation in WER. This performance gap confirms a strong sensitivity asymmetry: the Conformer-Transducer is critically dependent on the Decoder's fidelity. Consequently, effective compression requires exploiting the encoder's redundancy to allocate sufficient budget to the decoder, whereas the reverse strategy proves to be structurally inefficient.

\begin{table}[h]
    \caption{Impact of bit allocation (10MB budget). We compare strategies by varying the precision priority ($\uparrow$: High, $\downarrow$: Low).}
    \label{tab:ablation_priority}
    \centering
    \resizebox{\columnwidth}{!}{
    \begin{tabular}{l c c c c}
        \toprule
        \multirow{2}{*}{\textbf{Strategy}} & \multicolumn{2}{c}{\textbf{Precision Profile}} & \multicolumn{2}{c}{\textbf{WER (\%)}} \\
        \cmidrule(lr){2-3} \cmidrule(lr){4-5}
         & \textbf{Encoder} & \textbf{Decoder} & \textbf{Clean} & \textbf{Other} \\
        \midrule
        Uniform & 0.4 bpw & 0.4 bpw & 5.08 & 11.07 \\
        Inverse Priority & High ($\uparrow$) & Low ($\downarrow$) &  5.72 &  12.79 \\
        \textbf{LittleASR (Ours)} & \textbf{Low ($\downarrow$)} & \textbf{High ($\uparrow$)} & \textbf{3.57} & \textbf{8.75} \\
        \bottomrule
    \end{tabular}
    }
    \vspace{-1.5em}
\end{table}

\subsection{Computational Efficiency Analysis}
\label{sec:theoretical_cost}

% To analyze the hardware efficiency of LittleASR, we compare the theoretical arithmetic cost of a Conformer-Large FFN layer ($512 \times 2048$) at 0.5 bpw ($r \approx 205$). 
% A standard FP16 layer is dominated by heavy floating-point multiplications, requiring $2 \times d_{in} \times d_{out} \approx 2.10$M FLOPs. 
% In contrast, LittleASR utilizes binary weights ($\pm 1$), replacing these expensive multiplications with lightweight sign-bit operations (BOPs). 
% This decomposes the computational load into accumulations ($0.52$M FLOPs) and binary operations ($0.52$M BOPs). 
% Since BOPs incur negligible hardware cost compared to FP16 arithmetic~\cite{courbariaux2015binaryconnect}, the primary efficiency gain comes from the drastic reduction in FP16 operations ($2.10\text{M} \rightarrow 0.52\text{M}$).
% Table \ref{tab:theoretical_cost} details this comparison, highlighting the structural shift from expensive multiplications to lightweight operations.

To analyze the hardware efficiency of LittleASR, we compare the theoretical arithmetic cost of a Conformer-Large FFN layer ($512 \times 2048$) at 0.5 bpw ($r \approx 205$) in Table \ref{tab:theoretical_cost}. A standard FP16 layer requires $2 \times d_{in} \times d_{out} \approx 2.10$M FLOPs. In contrast, LittleASR utilizes binary weights ($\pm 1$), replacing these multiplications with lightweight sign-bit operations (BOPs). Since BOPs incur negligible hardware cost~\cite{courbariaux2015binaryconnect}, the primary efficiency gain comes from the drastic reduction in FP16 operations ($2.10\text{M} \rightarrow 0.52\text{M}$).

\begin{table}[h]
    \caption{Theoretical arithmetic operation count for an FFN layer ($512 \times 2048$) at 0.5 bpw.}
    \label{tab:theoretical_cost}
    \centering
    \resizebox{0.95\columnwidth}{!}{
    \begin{tabular}{l c c}
        \toprule
        \textbf{Metric} & \textbf{FP16 Baseline} & \textbf{LittleASR (0.5 bpw)} \\
        \midrule
        \textbf{FP16 Operations} (FLOPs) & 2.10 M & \textbf{0.52 M} \\
        \textbf{Binary Operations} (BOPs) & - & 0.52 M \\
        \bottomrule
    \end{tabular}
    }
    \vspace{-1.5em}
\end{table}

\section{Conclusion}
We proposed LittleASR to overcome the structural 1-bit compression limit of Conformer-Transducers. By leveraging continuous binary low-rank decomposition, our method unlocks the sub-1-bit regime inaccessible to rigid integer quantization. Guided by gradient-aware sensitivity, we demonstrate that aggressive Encoder compression is the key to financing the sensitive Decoder's fidelity. LittleASR effectively maintains stable recognition performance on LibriSpeech even at extreme sub-1-bit levels, offering a highly compact solution for strictly constrained edge devices.

% \section{Acknowledgments}

% {\color{blue}Acknowledgments should be included only in the camera-ready version, not in the version submitted for review. For regular papers, pages 5 and 6, and for long papers, pages 9 and 10, are reserved exclusively for acknowledgments, disclosures of the use of generative AI tools, and references. No other content may appear on these pages. Any appendices must be contained within the first four pages for regular papers and within the first eight pages for long papers.

% Acknowledgments and references may begin on an earlier page if space permits.}

% \ifcameraready
%      The Interspeech 2026 organizers
% \else
%      The authors
% \fi
% would like to thank ISCA and the organizing committees of past Interspeech conferences for their help and for kindly providing the previous version of this template.

\section{Generative AI Use Disclosure}

The authors used generative AI tools to assist with language editing and proofreading. All scientific claims, methodology, and experimental results were fully developed and verified by the authors.

\bibliographystyle{IEEEtran}
\bibliography{mybib}

@inproceedings{gulati2020conformer,
  title={Conformer: Convolution-augmented Transformer for Speech Recognition},
  author={Gulati, Anmol and Qin, James and Chiu, Chung-Cheng and Parmar, Niki and Zhang, Yu and Yu, Jiahui and Han, Wei and Wang, Shibo and Zhang, Zhengdong and Wu, Yonghui and others},
  booktitle={Proc. Interspeech 2020},
  pages={5036--5040},
  year={2020}
}

@inproceedings{kang2025genptq,
  title={GenPTQ: Green Post-Training Quantization for Large-Scale ASR Models with Mixed-Precision Bit Allocation},
  author={Kang, Beom Jin and Kim, Hyun},
  booktitle={Findings of the Association for Computational Linguistics: EMNLP 2025},
  pages={10704--10718},
  year={2025}
}

@article{li2025towards,
  title={Towards One-bit ASR: Extremely Low-bit Conformer Quantization Using Co-training and Stochastic Precision},
  author={Li, Zhaoqing and Xu, Haoning and Jin, Zengrui and Meng, Lingwei and Wang, Tianzi and Wang, Huimeng and Chen, Youjun and Cui, Mingyu and Hu, Shujie and Liu, Xunying},
  journal={arXiv preprint arXiv:2505.21245},
  year={2025}
}

@article{kuchaiev2019nemo,
  title={Nemo: a toolkit for building ai applications using neural modules},
  author={Kuchaiev, Oleksii and Li, Jason and Nguyen, Huyen and Hrinchuk, Oleksii and Leary, Ryan and Ginsburg, Boris and Kriman, Samuel and Beliaev, Stanislav and Lavrukhin, Vitaly and Cook, Jack and others},
  journal={arXiv preprint arXiv:1909.09577},
  year={2019}
}

@inproceedings{panayotov2015librispeech,
  title={Librispeech: an asr corpus based on public domain audio books},
  author={Panayotov, Vassil and Chen, Guoguo and Povey, Daniel and Khudanpur, Sanjeev},
  booktitle={2015 IEEE international conference on acoustics, speech and signal processing (ICASSP)},
  pages={5206--5210},
  year={2015},
  organization={IEEE}
}

@inproceedings{ding20224,
  title={4-bit Conformer with Native Quantization Aware Training for Speech Recognition},
  author={Ding, Shaojin and He, Yanzhang and Lew, Lukasz and Agrawal, Shivani and others},
  booktitle={Proc. Interspeech 2022},
  pages={1711--1715},
  year={2022}
}

@inproceedings{gao2021extremely,
  title={Extremely Low Footprint End-to-End ASR System for Smart Device},
  author={Gao, Zhifu and Yao, Yiwu and Zhang, Shiliang and Yang, Jun and Lei, Ming and McLoughlin, Ian},
  booktitle={Proc. Interspeech 2021},
  pages={4548--4552},
  year={2021}
}

@article{lee2025littlebit,
  title={LittleBit: Ultra Low-Bit Quantization via Latent Factorization},
  author={Lee, Banseok and Kim, Dongkyu and You, Youngcheon and Kim, Youngmin},
  journal={arXiv preprint arXiv:2506.13771},
  year={2025}
}

@inproceedings{chauhan2024training,
  title={Training Large ASR Encoders With Differential Privacy},
  author={Chauhan, Geeticka and Chien, Steve and Thakkar, Om and Thakurta, Abhradeep and Narayanan, Arun},
  booktitle={2024 IEEE Spoken Language Technology Workshop (SLT)},
  pages={102--109},
  year={2024},
  organization={IEEE}
}

@inproceedings{rybakov2024usm,
  title={USM RNN-T model weights binarization},
  author={Rybakov, Oleg and Serdyuk, Dmitriy and Zheng, Chengjian},
  booktitle={Proc. Interspeech 2024},
  pages={4508--4512},
  year={2024}
}

@inproceedings{kim2017joint,
  title={Joint CTC-attention based end-to-end speech recognition using multi-task learning},
  author={Kim, Suyoun and Hori, Takaaki and Watanabe, Shinji},
  booktitle={2017 IEEE international conference on acoustics, speech and signal processing (ICASSP)},
  pages={4835--4839},
  year={2017},
  organization={IEEE}
}

@inproceedings{rathod2022multi,
  title={Multi-stage Progressive Compression of Conformer Transducer for On-device Speech Recognition},
  author={Rathod, Jash and Dawalatabad, Nauman and SINGH, SHATRUGHAN and Gowda, Dhananjaya},
  booktitle={Proc. Interspeech 2022},
  pages={1691--1695},
  year={2022}
}

@article{watanabe2017hybrid,
  title={Hybrid CTC/attention architecture for end-to-end speech recognition},
  author={Watanabe, Shinji and Hori, Takaaki and Kim, Suyoun and Hershey, John R and Hayashi, Tomoki},
  journal={IEEE Journal of Selected Topics in Signal Processing},
  volume={11},
  number={8},
  pages={1240--1253},
  year={2017},
  publisher={IEEE}
}

@inproceedings{chan2016listen,
  title={Listen, attend and spell: A neural network for large vocabulary conversational speech recognition},
  author={Chan, William and Jaitly, Navdeep and Le, Quoc and Vinyals, Oriol},
  booktitle={2016 IEEE international conference on acoustics, speech and signal processing (ICASSP)},
  pages={4960--4964},
  year={2016},
  organization={IEEE}
}

@inproceedings{zhou2022efficient,
  title={Efficient Training of Neural Transducer for Speech Recognition},
  author={Zhou, Wei and Michel, Wilfried and Schl{\"u}ter, Ralf and Ney, Hermann},
  booktitle={Proc. Interspeech 2022},
  pages={2058--2062},
  year={2022}
}

@article{graves2012sequence,
  title={Sequence transduction with recurrent neural networks},
  author={Graves, Alex},
  journal={arXiv preprint arXiv:1211.3711},
  year={2012}
}

@article{courbariaux2015binaryconnect,
  title={Binaryconnect: Training deep neural networks with binary weights during propagations},
  author={Courbariaux, Matthieu and Bengio, Yoshua and David, Jean-Pierre},
  journal={Advances in neural information processing systems},
  volume={28},
  year={2015}
}

@inproceedings{yao2021hawq,
  title={Hawq-v3: Dyadic neural network quantization},
  author={Yao, Zhewei and Dong, Zhen and Zheng, Zhangcheng and Gholami, Amir and Yu, Jiali and Tan, Eric and Wang, Leyuan and Huang, Qijing and Wang, Yida and Mahoney, Michael and others},
  booktitle={International Conference on Machine Learning},
  pages={11875--11886},
  year={2021},
  organization={PMLR}
}

@inproceedings{shen2020q,
  title={Q-bert: Hessian based ultra low precision quantization of bert},
  author={Shen, Sheng and Dong, Zhen and Ye, Jiayu and Ma, Linjian and Yao, Zhewei and Gholami, Amir and Mahoney, Michael W and Keutzer, Kurt},
  booktitle={Proceedings of the AAAI conference on artificial intelligence},
  volume={34},
  number={05},
  pages={8815--8821},
  year={2020}
}

@article{bengio2013estimating,
  title={Estimating or propagating gradients through stochastic neurons for conditional computation},
  author={Bengio, Yoshua and L{\'e}onard, Nicholas and Courville, Aaron},
  journal={arXiv preprint arXiv:1308.3432},
  year={2013}
}

@inproceedings{jacob2018quantization,
  title={Quantization and training of neural networks for efficient integer-arithmetic-only inference},
  author={Jacob, Benoit and Kligys, Skirmantas and Chen, Bo and Zhu, Menglong and Tang, Matthew and Howard, Andrew and Adam, Hartwig and Kalenichenko, Dmitry},
  booktitle={Proceedings of the IEEE conference on computer vision and pattern recognition},
  pages={2704--2713},
  year={2018}
}

@inproceedings{hua2018pointwise,
  title={Pointwise convolutional neural networks},
  author={Hua, Binh-Son and Tran, Minh-Khoi and Yeung, Sai-Kit},
  booktitle={Proceedings of the IEEE conference on computer vision and pattern recognition},
  pages={984--993},
  year={2018}
}

@article{hochreiter1997long,
  title={Long short-term memory},
  author={Hochreiter, Sepp and Schmidhuber, J{\"u}rgen},
  journal={Neural computation},
  volume={9},
  number={8},
  pages={1735--1780},
  year={1997},
  publisher={MIT press}
}

\end{document}